\documentclass[conference]{IEEEtran}
\IEEEoverridecommandlockouts
\usepackage{cite}
\usepackage{amsmath,amssymb,amsfonts,amsthm}
\usepackage{multirow}
\usepackage{booktabs}
\usepackage{array}
\usepackage{algorithmic}
\usepackage{graphicx}
\usepackage{textcomp}
\usepackage{microtype} % font expansion/protrusion: tighter line breaking, no change to fonts or margins
\usepackage{xcolor}

\usepackage{subfiles}

\usepackage{comment}

\theoremstyle{plain}
\newtheorem{theorem}{Theorem}[section]
\newtheorem{proposition}[theorem]{Proposition}
\newtheorem{lemma}[theorem]{Lemma}
\newtheorem{corollary}[theorem]{Corollary}
\theoremstyle{definition}

\newtheorem{assumption}[theorem]{Assumption}
\theoremstyle{remark}

\usepackage[colorlinks=true,linkcolor=black,citecolor=blue,urlcolor=blue,backref=page]{hyperref}

\def\BibTeX{{\rm B\kern-.05em{\sc i\kern-.025em b}\kern-.08em
    T\kern-.1667em\lower.7ex\hbox{E}\kern-.125emX}}

\usepackage{my_symbol}

\usepackage{cleveref}

\begin{document}

\title{On the Robustness of Geometric Graph Neural Networks to Manifold Perturbations\\
}

\IEEEoverridecommandlockouts % put in the preamble, before \begin{document}

\author{\IEEEauthorblockN{Caio F. Deberaldini Netto, Joshua Brown, and Luana Ruiz}
\thanks{The authors are with the Department of Applied Mathematics and Statistics, Johns Hopkins University, Baltimore, MD, USA. E-mails: \{cnetto1, jbrow384, lrubini1\}@jh.edu. C. Netto was partially supported by the Amazon AI PhD fellowship.}}
% \and
% \and
% \and

\maketitle

\begin{abstract}
When graph neural networks (GNNs) are trained on graphs built from embeddings of manifold-valued data, the graph operator is tied to the data itself, so that perturbing a handful of embeddings can reshape every edge of the underlying kernel. Whether this fragility propagates to the output of the trained GNN is the question we address in this paper. Starting from a perturbation model at the level of the embeddings, we derive deterministic, expected, and high-probability bounds on the induced Gaussian-kernel deviation, and propagate them through a GNN to obtain an end-to-end output-stability guarantee that makes explicit the roles of the kernel bandwidth, the embedding geometry, the perturbation energy, the sample size, and the network amplification factor. Across four image-classification benchmarks, the resulting bounds predict, both in shape and in relative magnitude, the output deviations we observe in practice.
\end{abstract}


\section{Introduction}
\label{sec:introduction}
Graph neural networks (GNNs) have become prevalent for learning on irregular domains, with applications ranging from molecular property prediction~\cite{gilmer2017neural} to recommendation~\cite{gao2023recsys_graph_survey} and physical-system modeling~\cite{sanchez2020learning}. A substantial portion of their theoretical appeal stems from stability and transferability guarantees: small perturbations of the underlying graph, whether from noise, missing edges, or a change in the sampling resolution, should translate into proportionally small changes in the output~\cite{ruiz2021graphon-filters,wang2024stability}. When the graph itself is constructed from data, however, this perturbation can originate not from the graph but from the signals used to build it.

Specifically, this is the case in manifold-based pipelines, which emerge around the manifold hypothesis~\cite{calder2022improved,wang2024transf,netto2025impmnn,netto2025graphsmsl}: given embeddings produced by a learned or classical dimensionality-reduction map, a geometric graph is built from computed interactions --- e.g, obtained by a Gaussian kernel ---, and a GNN is trained on the resulting graph. In this construction, classical works have shown the convergence of the geometric graph Laplacian and the Laplace--Beltrami operator of the underlying manifold as the number of samples grows~\cite{belkin2008towards,berard2006spectral}, which justifies studying manifold learning through graph-based proxies. But the same construction couples the graph operator tightly to the embeddings, meaning that embedding perturbations deform every edge incident to corresponding nodes, and, hence, the entire kernel that drives message-passing. Understanding how these embedding-level perturbations propagate through the GNN is the question we address in this paper.

\noindent \textbf{Contributions.} Building on previous work on manifold-aware GNNs~\cite{wang2024transf,netto2025graphsmsl}, we develop an end-to-end stability analysis of geometric GNNs under embedding perturbations. We first control the deviation of the Gaussian-kernel operator induced by bounded perturbations of the embeddings, both deterministically and in expectation and with high probability under a standard Gaussian noise model; we then propagate this operator-level control through the layers of the network to obtain a stability guarantee on the GNN output itself. The resulting bounds isolate the roles of the kernel smoothing, the embedding geometry, the perturbation energy, the sample size, and the architecture, each in a form that is explicit enough to be acted upon. Image-classification experiments corroborate the analysis: the model is stable, with output deviations that grow proportionally to the perturbation magnitude across several orders of magnitude.

\noindent \textbf{Related work.} Stability of GNNs has been studied extensively for convolutional architectures~\cite{gama19-stability,gama2020graphs,ruiz2021stability,wang2021stability}, and is closely tied to the transferability theory that formalizes GNN behavior across graphs of different sizes or sampling regimes~\cite{levie2019transferability,ruiz20-transf,ruiz2021transferability,maskey2021transferability,keriven2020convergence}. In the manifold limit, geometric graphs built from data converge to a continuum operator~\cite{belkin2008towards,calder2022improved}, and stability of the finite-graph model inherits from stability of this limit~\cite{wang2021manifold,wang2024stability,wang2024transf}. More recently, probabilistic stability analyses of graph convolutional networks have derived general-purpose bounds parametrized by an abstract filter perturbation~\cite{zhang2025stabilitygraphconvolutionalneural}; by making structural assumptions on the perturbations, our operator-level bounds can be composed with theirs, as we detail in Section~\ref{sec:method}. Finally, our pipeline sits naturally in the broader geometric deep learning programme~\cite{bronstein17-geomdeep,kipf17-classifgcnn,defferrard17-cnngraphs,hamilton2017inductive}.

%\textbf{Paper organization.} After laying out the necessary background on manifolds, geometric graphs, and GNNs in Section~\ref{sec:background}, we present our perturbation model and stability results in Section~\ref{sec:method}, support them empirically in Section~\ref{sec:experiments}, and close with concluding remarks in Section~\ref{sec:conclusions}.

\section{Background}
\label{sec:background}
We start out by reviewing the main concepts that we use throughout this work, and that will serve as the foundation to our stability analysis.

\subsection{Manifolds and the Laplace-Beltrami operator}
A manifold $\ccalM$ is a topological space that locally resembles a Euclidean space at each point $u \in \ccalM$. Such geometric structures play a central role in modern graph signal processing and graph machine learning. One example of such a role is the well-known manifold hypothesis, which states that high-dimensional data concentrate near or on a $d$-dimensional submanifold $\ccalM$ embedded in a Euclidean space $\reals^D$, where $d\ll D$.

Because these embedded submanifolds are locally Euclidean, the manifold can be approximated by a Euclidean space through its tangent space. The \textit{tangent space} of a manifold $\ccalM$ at a point $u\in \ccalM$ is defined as the set of all tangent vectors at $u$. Formally, a vector $v\in \reals^D$ is a \textit{tangent vector} of $\ccalM$ at $u$ if there exists a smooth curve $\gamma\colon \reals \to \ccalM$, with $\gamma(0) = u$ and $\dot{\gamma}(0) = v$. Therefore, the \textit{tangent space} at $u$ is defined as $\ccalT_u\ccalM = \{\dot{\gamma}(0) \ | \ \gamma \ \text{is smooth}, \ \gamma(0) = u\}$. The union of all such tangent spaces defines the \textit{tangent bundle} $\ccalT\ccalM$ of the manifold $\ccalM$.

Equipped with such notation, we can now proceed to define operations over functions on the manifold $\ccalM$. Let $\ccalX\colon \ccalM \to \reals^D$, $\ccalX \in \ccalC^\infty(\ccalM)$ be such a function. Then, for any vector $v \in \ccalT_u\ccalM$ and smooth curve $\gamma$ such that $\gamma(0) = u$ and $\dot{\gamma}(0) = v$, the \textit{gradient} $\nabla\ccalX \in \ccalT\ccalM$ is a vector field satisfying $\langle \nabla\ccalX, v\rangle = \left.\tfrac{d}{dt}\right|_{t=0}(\ccalX\circ \gamma)(t)$. In addition, another operation defined over functions on a manifold is the divergence. Given a vector field $V \in \ccalT\ccalM$ and an orthonormal basis $(e_1, \dots, e_n)$ of $\ccalT_u\ccalM$, the \textit{divergence} $\nabla\cdot V \in \ccalC^\infty(\ccalM)$ is defined as $\nabla \cdot V = \sum_{i=1}^n\langle\partial_iV, e_i\rangle$.

For those embedded submanifolds, the composition of these operations --- gradient and divergence --- gives rise to the so-called Laplace-Beltrami (LB) operator \cite{berard2006spectral} $\ccalL\colon \ccalC^\infty(\ccalM) \to \ccalC^\infty(\ccalM)$:
\begin{equation}  
    \ccalL \ccalX = -\nabla \cdot (\nabla\ccalX).
\end{equation}

In the case when $\ccalM$ is \textit{compact}, the LB operator is self-adjoint and positive semi-definite, thus admitting a discrete non-negative spectrum, with eigenvalues $\lambda_i$ and eigenfunctions $\phi_i$ ($i=1, 2, \dots$).

\subsection{Geometric graphs and graph Laplacian convergence}

In most practical settings, the manifold $\ccalM$ is not known explicitly; instead, we are given a finite collection of samples presumed to lie on (or near) it. A standard way to exploit this data is to build a \textit{geometric graph} that mimics the local geometry of $\ccalM$ \cite{calder2022improved,wang2024transf,netto2025impmnn}. Suppose that, for each sample $i$, we have access to an embedding $z_i \in \reals^D$ --- obtained, for instance, via a dimensionality reduction method such as PCA or a learnable latent space model \cite{kingma2019introduction} --- and identify it with the ambient-space coordinate $z_i = \ccalX(u_i)$. Taking the samples as nodes of an undirected graph $G$, we assign to each pair $(i,j)$ an edge weight measuring their similarity in embedding space,
\begin{equation} \label{eqn:geom_graph}
w_{ij} =
\begin{cases}
    \exp\!\left(-\dfrac{\|z_i-z_j\|^2}{2\sigma^2}\right) & i \neq j, \\
     0 & i = j.
\end{cases}
\end{equation}
For $n$ samples, the resulting weighted adjacency matrix $A_n \in \reals^{n \times n}$ is given entry-wise by $[A_n]_{ij} = w_{ij}$, from which we form the (unnormalized) graph Laplacian $L_n = \mbox{diag}(A_n\boldsymbol{1}) - A_n$.

What makes this construction meaningful from a manifold perspective is that $L_n$ becomes an increasingly accurate proxy for the LB operator of $\ccalM$ as the sample size grows. To formalize this, we extend $L_n$ to an operator $\ccalL_n$ acting on smooth functions $\ccalX \in \ccalC^\infty(\ccalM)$ by \cite{belkin2008towards}
\begin{equation}
\ccalL_n \ccalX(u) = \frac{1}{n}\sum_{i=1}^n \big(\ccalX(u) - \ccalX(u_i)\big)\, e^{-\frac{\|u-u_i\|^2}{2\sigma_n^2}}.
\end{equation}
Provided the bandwidths $\{\sigma_n\}$ are scaled appropriately with $n$, one obtains the point-wise limit
\begin{equation}
\lim_{n \to \infty} \frac{1}{\sigma_n^{2m+2}}\, \ccalL_n \ccalX(u) = C_\ccalM\, \ccalL \ccalX(u),
\end{equation}
with $C_\ccalM$ a constant depending only on the manifold. That is, the Laplacian of a geometric graph whose edge weights are computed from embeddings $z_i = \ccalX(u_i)$ as in \eqref{eqn:geom_graph} recovers, in the large-sample limit, the LB operator of the underlying manifold.

\subsection{Graph neural networks (GNNs)}

GNNs extend the neural network paradigm to data indexed by the nodes of a graph. Their defining feature is that the linear component of every layer is constrained to operate consistently with the graph's connectivity. Operationally, this amounts to expressing it as a polynomial in a matrix representation of the graph --- most commonly, the adjacency matrix or the Laplacian. In what follows, we take the graph Laplacian $L_n \in \reals^{n \times n}$ as this representation, and write the $\ell$th layer of the GNN as \cite{ruiz2020gnns}
\begin{align} \label{eqn:gnn_layer}
    X_{\ell} = \rho\!\left( \sum_{k=0}^{K-1} L_n^k X_{\ell-1} W_{\ell k} \right),
\end{align}
where $X_{\ell-1} \in \reals^{n \times D_{\ell-1}}$ and $X_{\ell} \in \reals^{n \times D_{\ell}}$ denote the node features entering and leaving layer $\ell$, and the matrices $W_{\ell k} \in \reals^{D_{\ell-1} \times D_\ell}$ collect the trainable coefficients of the polynomial. The nonlinearity $\rho\colon \reals \to \reals$ (e.g., ReLU or sigmoid) is applied component-wise.
% , i.e., $[\rho(X)]_{ij} = \rho([X]_{ij})$.

An $L$-layer GNN consumes an input $X$ by setting $X_0 = X$ and successively applying \eqref{eqn:gnn_layer} until reaching the output $Y = X_{L}$. When convenient, we summarize the whole cascade as $Y = \Phi_\ccalW(X, L_n)$, with $\ccalW = \{W_{\ell k}\}_{\ell,k}$ gathering the learnable parameters from every layer.

The ingredients introduced above --- manifold-valued data, geometric graph constructions, and GNNs parametrized by the resulting kernel --- are precisely the ones that will be perturbed in the stability analysis of Section~\ref{sec:method}.

% \subsection{Manifold neural networks (MNNs) and GNN convergence}
\section{From Manifold Perturbations to GNN Stability}
\label{sec:method}

We consider learning problems whose inputs admit a latent low-dimensional structure, well-approximated by a data manifold $\ccalM \subset \reals^D$. Following~\cite{netto2025impmnn}, we obtain an embedding $z \in \reals^D$ of each input through a pretrained encoder (the deterministic mean branch of a CNN-VAE in our experiments), and denote by $Z$ the collection of embeddings. To match the uniform-sampling assumption of our analysis, we resample $Z$ by drawing $n$ points uniformly in the coordinate-wise bounding hypercube of $Z$ and replacing each by its $L_2$-nearest element in $Z$. We then build a weighted graph $G$ on $V = \{v_1,\dots,v_n\}$ by connecting each $v_i$ to its $k$-nearest neighbors with Gaussian-kernel weights as in~\eqref{eqn:geom_graph}, and denote the resulting kernel matrix by $S \in \reals^{n \times n}$.

\subsection{Manifold perturbation model}
\label{sec:perturb}

We study how the output of a GNN trained on $G$ reacts to perturbations of the embeddings, which deform the kernel graph built from~\eqref{eqn:geom_graph}. Each embedding $z_i$ is replaced by $z_i' = z_i + e_i$, giving $Z' = Z + E$ with $E = [e_1, \dots, e_n]^\top$ and a perturbed kernel $S'_{ij} = \exp(-\|z_i' - z_j'\|^2/(2\sigma^2))$. We make no assumption on how $E$ is generated. Lemma~III.3 and Theorem~III.5 hold for arbitrary perturbations, and the assumptions below only enter Proposition~III.4 and the probabilistic refinements of Section~III-C.

\begin{assumption}[Bounded perturbations]
\label{asm:bounded}
There exists a constant $C_1>0$ such that $\|e_i\|_2^2 \le C_1/n$ for all $i \in [n]$.
\end{assumption}

\noindent\emph{Remark.} The $1/n$ scaling controls $\|E\|_F^2 \le C_1$ uniformly in $n$, so that refining the graph does not inflate the total perturbation energy~\cite{ruiz2021graphon-filters,wang2024stability}.

\begin{assumption}[Independence]
\label{asm:indep}
The perturbations $\{e_i\}_{i=1}^n$ are mutually independent. For the probabilistic refinements of Corollaries~\ref{cor:expect}--\ref{cor:hpb}, we additionally assume them to be identically distributed, with $e_i \sim \ccalN(0, \tau^2 I_D)$.
\end{assumption}

\subsection{End-to-end GNN stability}
\label{sec:stability}

Let $\Phi_\ccalW$ be an $L$-layer GNN acting on $(Z, S)$ as in~\eqref{eqn:gnn_layer}. We bound $\|\Phi_\ccalW(Z', S')-\Phi_\ccalW(Z, S)\|$ in two stages: we first control $\|S'-S\|_F$ in terms of $\|E\|_F$, then propagate it through $L$ layers of message-passing.

\begin{lemma}[Entry-wise kernel deviation]
\label{lem:entry}
Under the setup of Section~\ref{sec:perturb}, suppose $\|z_i\|\le R$ for all $i$. Then for every $i,j \in [n]$,
\[
\bigl|S'_{ij}-S_{ij}\bigr|^{2} \leq
\frac{1}{2\sigma^4}\Bigl(16 R^{2}|e_i-e_j|^{2}
+ |e_i-e_j|^{4}\Bigr).
\]
\end{lemma}
\begin{proof}[Proof sketch]
% {\blue{Letting $\Delta e_{ij}=e_i-e_j$, $r_{ij} = |z_i - z_j|^2$ and expanding the perturbed distance between embeddings yields \[ |r'_{ij} - r_{ij}| \leq 2|z_i - z_j| |\Delta e_{ij} | + |\Delta e_{ij}|^2 \leq 4R|\Delta e_{ij}|+|\Delta e_{ij}|^2. \] Since the Gaussian kernel $k(r) = \exp(-r/(2\sigma^2))$ is $1/(2\sigma^2)$-Lipschitz on $[0,\infty)$, the mean value theorem gives \[ |S'_{ij}-S_{ij}| \leq \frac{1}{2\sigma^2} (4R|\Delta e_{ij}|+|\Delta e_{ij}|^2). \] Squaring and applying $(a+b)^2\le 2a^2+2b^2$ yields the result.}}
{Letting $\Delta e_{ij}=e_i-e_j$, $r_{ij} = |z_i - z_j|^2$ and expanding the perturbed distance between embeddings yields \[ |r'_{ij} - r_{ij}| \leq 2|z_i - z_j| |\Delta e_{ij} | + |\Delta e_{ij}|^2 \leq 4R|\Delta e_{ij}|+|\Delta e_{ij}|^2. \] Since the Gaussian kernel $k(r) = \exp(-r/(2\sigma^2))$ is $1/(2\sigma^2)$-Lipschitz on $[0,\infty)$, the mean value theorem gives \[ |S'_{ij}-S_{ij}| \leq \frac{1}{2\sigma^2} (4R|\Delta e_{ij}|+|\Delta e_{ij}|^2). \] Squaring and applying $(a+b)^2\le 2a^2+2b^2$ yields the result.}
\end{proof}

Lemma~\ref{lem:entry} isolates two sources of per-edge deviation: one quadratic in the incident-node perturbation and scaled by the squared embedding radius $R^2$, and one purely quartic in it. For small perturbations, the quadratic term dominates, so that taking square roots yields $|S'_{ij}-S_{ij}| = \ccalO(R\,\|e_i-e_j\|/\sigma^2)$. The $\sigma^{-2}$ factor is a first manifestation of the kernel-bandwidth smoothing effect: wider kernels dampen the per-entry sensitivity to perturbed distances, at the usual cost of reduced discriminative power.

Summing the entry-wise bound over all node pairs controls the Frobenius deviation of the kernel matrix.

\begin{proposition}[Frobenius kernel deviation]
\label{prop:kernel}
Under Assumption~\ref{asm:bounded} and the setup of Section~\ref{sec:perturb},
\[
\|S'-S\|_F \leq
\frac{\sqrt{n}}{\sigma^{2}}
\sqrt{\,16R^{2}\|E\|_F^{2}
+ \tfrac{5\,C_1^{2}}{n}
+ \tfrac{3\,\|E\|_F^{4}}{n}\,}.
\]
\end{proposition}
\begin{proof}[Proof sketch]
% \blue{Summing Lemma III.3 over $(i,j)$ gives
% \[
% \|S'-S\|_F^2\leq \frac{1}{2\sigma^4}
% \left(16R^2\sum_{i,j}|e_i-e_j|^2+
% \sum_{i,j}|e_i-e_j|^4\right).
% \]
% Moreover,
% \[
% \sum_{i,j}|e_i-e_j|^2
% =2n\|E\|_F^2-2\Big|\sum_i e_i\Big|^2
% \leq 2n\|E\|_F^2,
% \]
% while the triangle and Hölder inequalities imply
% \[
% \sum_{i,j}|e_i-e_j|^4
% \leq 10n\sum_i|e_i|^4+6\|E\|_F^4
% \leq 10C_1^2+6\|E\|_F^4,
% \]
% where the last inequality follows from Assumption~\ref{asm:bounded}. Substitution and taking square roots conclude the proof.}
{Summing Lemma III.3 over $(i,j)$ gives
\[
\|S'-S\|_F^2\leq \frac{1}{2\sigma^4}
\left(16R^2\sum_{i,j}|e_i-e_j|^2+
\sum_{i,j}|e_i-e_j|^4\right).
\]
Moreover,
\[
\sum_{i,j}|e_i-e_j|^2
=2n\|E\|_F^2-2\Big|\sum_i e_i\Big|^2
\leq 2n\|E\|_F^2,
\]
while the triangle and Hölder inequalities imply
\[
\sum_{i,j}|e_i-e_j|^4
\leq 10n\sum_i|e_i|^4+6\|E\|_F^4
\leq 10C_1^2+6\|E\|_F^4,
\]
where the last inequality follows from Assumption~\ref{asm:bounded}. Substitution and taking square roots conclude the proof.}
\end{proof}

Proposition~\ref{prop:kernel} is linear in $\|E\|_F$ in the dominant term and quartic in the correction: for small perturbations the kernel deforms proportionally to the total perturbation energy, while the $\ccalO(\|E\|_F^4/n)$ contribution breaks this proportionality once the perturbation is no longer local. The linear dependence on $R$ reflects that embeddings farther from the origin leave pairwise distances more room to vary under a fixed perturbation. The $\sqrt{n}$ factor should be read in context: it grows with the number of perturbed nodes, but Assumption~\ref{asm:bounded} forces each $\|e_i\|^2$ to vanish at rate $1/n$, so for bounded-energy perturbations the bound grows only sublinearly in $n$; if instead only a fixed number of nodes is perturbed while $n$ grows, the relevant sum collapses and no inflation with $n$ is to be expected.

\begin{theorem}[Stability of GNN outputs]
\label{thm:main}
% \textcolor{blue}{Let $\Phi_{\mathcal W}$ be an $L$-layer GNN defined by
% \[
% H^{(0)}=Z,
% \quad
% H^{(\ell+1)}
% =
% p_\ell\!\left(SH^{(\ell)}W_\ell\right),
% \quad \ell=0,\dots,L-1,
% \]
% and let the perturbed GNN representations be
% \[
% \widetilde H^{(0)}=Z'=Z+E,
% \quad
% \widetilde H^{(\ell+1)}
% =
% p_\ell\!\left(S'\widetilde H^{(\ell)}W_\ell\right).
% \]
% Assume that each activation $p_\ell$ satisfies $p_\ell(0)=0$ and is
% $L_\ell$-Lipschitz with respect to the Frobenius norm. Define
% \[
% A_\ell:=L_\ell\|W_\ell\|_2,
% \ \ \
% \mathcal A_{\mathcal W}:=\prod_{\ell=0}^{L-1}A_\ell,
% \ \ \
% \rho:=\max\{\|S\|_2,\|S'\|_2\}.
% \]
% Then, for $\delta_L=
% \|\Phi_{\mathcal W}(Z',S')-\Phi_{\mathcal W}(Z,S)\|_F$,
% \[
% \delta_L
% \le \mathcal A_{\mathcal W}\rho^L\|E\|_F
% +
% L\mathcal A_{\mathcal W}\rho^{L-1}\|Z\|_F\|S'-S\|_2.
% \]}
{Let $\Phi_{\mathcal W}$ be an $L$-layer GNN defined by
\[
H^{(0)}=Z,
\quad
H^{(\ell+1)}
=
p_\ell\!\left(SH^{(\ell)}W_\ell\right),
\quad \ell=0,\dots,L-1,
\]
and let the perturbed GNN representations be
\[
\widetilde H^{(0)}=Z'=Z+E,
\quad
\widetilde H^{(\ell+1)}
=
p_\ell\!\left(S'\widetilde H^{(\ell)}W_\ell\right).
\]
Assume that each activation $p_\ell$ satisfies $p_\ell(0)=0$ and is
$L_\ell$-Lipschitz with respect to the Frobenius norm. Define
\[
A_\ell:=L_\ell\|W_\ell\|_2,
\ \ \
\mathcal A_{\mathcal W}:=\prod_{\ell=0}^{L-1}A_\ell,
\ \ \
\rho:=\max\{\|S\|_2,\|S'\|_2\}.
\]
Then, for $\delta_L=
\|\Phi_{\mathcal W}(Z',S')-\Phi_{\mathcal W}(Z,S)\|_F$,
\[
\delta_L
\le \mathcal A_{\mathcal W}\rho^L\|E\|_F
+
L\mathcal A_{\mathcal W}\rho^{L-1}\|Z\|_F\|S'-S\|_2.
\]}
\end{theorem}
% \vspace{-2.5em}
\begin{proof}[Proof sketch]
{
Set $\delta_\ell:=\|\widetilde H^{(\ell)}-H^{(\ell)}\|_F$ and
$\Delta S:=\|S'-S\|_2$. Then $\delta_0=\|E\|_F$. Lipschitz continuity and the
decomposition $S'\widetilde H^{(\ell)}-SH^{(\ell)}
=
S'(\widetilde H^{(\ell)}-H^{(\ell)})
+
(S'-S)H^{(\ell)}$
% \[
% S'\widetilde H^{(\ell)}-SH^{(\ell)}
% =
% S'(\widetilde H^{(\ell)}-H^{(\ell)})
% +
% (S'-S)H^{(\ell)}
% \]
give
\[
\delta_{\ell+1}
\le
A_\ell\left(\rho\delta_\ell+\Delta S\|H^{(\ell)}\|_F\right).
\]
Also, since $p_\ell(0)=0$,
\[
\|H^{(\ell)}\|_F
\le
\left(\prod_{k=0}^{\ell-1}A_k\right)\rho^\ell\|Z\|_F.
\]
Substituting this into the recursion and unrolling over $\ell=0,\dots,L-1$
yields
\[
\delta_L
\le
\mathcal A_{\mathcal W}\rho^L\|E\|_F
+
L\mathcal A_{\mathcal W}\rho^{L-1}\Delta S\|Z\|_F.
\]
Since $\delta_L=
\|\Phi_{\mathcal W}(Z',S')-\Phi_{\mathcal W}(Z,S)\|_F$ and
$\Delta S=\|S'-S\|_2$, the claim follows.}
% \textcolor{blue}{
% Set $\delta_\ell:=\|\widetilde H^{(\ell)}-H^{(\ell)}\|_F$ and
% $D:=\|S'-S\|_2$. Then $\delta_0=\|E\|_F$. Lipschitz continuity and the
% decomposition $S'\widetilde H^{(\ell)}-SH^{(\ell)}
% =
% S'(\widetilde H^{(\ell)}-H^{(\ell)})
% +
% (S'-S)H^{(\ell)}$
% % \[
% % S'\widetilde H^{(\ell)}-SH^{(\ell)}
% % =
% % S'(\widetilde H^{(\ell)}-H^{(\ell)})
% % +
% % (S'-S)H^{(\ell)}
% % \]
% give
% \[
% \delta_{\ell+1}
% \le
% A_\ell\left(\rho\delta_\ell+D\|H^{(\ell)}\|_F\right).
% \]
% Also, since $p_\ell(0)=0$,
% \[
% \|H^{(\ell)}\|_F
% \le
% \left(\prod_{k=0}^{\ell-1}A_k\right)\rho^\ell\|Z\|_F.
% \]
% Substituting this into the recursion and unrolling over $\ell=0,\dots,L-1$
% yields
% \[
% \delta_L
% \le
% \mathcal A_{\mathcal W}\rho^L\|E\|_F
% +
% L\mathcal A_{\mathcal W}\rho^{L-1}D\|Z\|_F.
% \]
% Since $\delta_L=
% \|\Phi_{\mathcal W}(Z',S')-\Phi_{\mathcal W}(Z,S)\|_F$ and
% $D=\|S'-S\|_2$, the claim follows.}
\end{proof}
Theorem~\ref{thm:main} is deterministic and holds for any perturbation $E$, independently of its distribution.
{It decomposes GNN stability into two error sources. The first term reflects the effect of perturbing the input embeddings from $Z$ to $Z' = Z + E$. The perturbation is then propagated through all $L$ layers of the graph convolution, leading to the multiplication by the factor $\rho^L$ in addition to the network amplification factor $\mathcal{A_{\mathcal W}}$. The second term reflects the various effects of kernel change from $S$ to $S'$: $\|S'-S\|_2$ measures the direct change in the Gaussian kernel, $\|Z\|_F$ is the operator perturbation acting on the unperturbed signal that is propagated through the network, and $L$ reflects the different layers at which a kernel perturbation can enter.

With this, the theorem separates the stability behavior into an input perturbation term and a kernel perturbation term, both multiplied by the same network amplification factor $\mathcal A_{\mathcal W}$. Larger model depth, activation Lipschitz constants, or weight spectral norms increase this factor multiplicatively, which is consistent with the usual motivation for spectral regularization and normalization mechanisms. While discussed after the following probabilistic enhancements to the theorem, the potential improved stability estimate under normalized kernel matrices is worth nothing; particularly, with $\rho$ measuring graph propagation amplification, bounding $\rho \leq 1$ yields the cleaner bound $\delta_L \le \mathcal A_{\mathcal W}\|E\|_F + L\mathcal A_{\mathcal W}\|Z\|_F\|S'-S\|_2.$
% \[
% \delta_L
% \le
% \mathcal A_{\mathcal W}\|E\|_F
% +
% L\mathcal A_{\mathcal W}\|Z\|_F\|S'-S\|_2.
% \]
}

\subsection{Probabilistic refinements}
\label{sec:prob}

Under Assumption~\ref{asm:indep}, Proposition~\ref{prop:kernel} admits the following expected and high-probability refinements. 
% Proof sketches are omitted for brevity; however, these are available in the full paper.

\begin{corollary}[Expected kernel and GNN deviation]
\label{cor:expect}
Under the setup of Section~\ref{sec:perturb} with $\|z_i\|\le R$ and $e_i \sim \ccalN(0,\tau^2 I_D)$ independently, we have
\[
\E{\|S'-S\|_F} \leq \frac{n}{\sigma^2}\sqrt{16 R^2 \tau^2 D + 2\tau^4 D(D+2)},
% \] \textcolor{blue}{which, letting $\mathcal A:=\prod_{\ell=0}^{L-1}A_\ell$ with $A_\ell$ defined as before, yields
% \[
% \begin{aligned}
% &\mathbb E\bigl[
% \|\Phi_{\mathcal W}(Z',S')-\Phi_{\mathcal W}(Z,S)\|_F
% \bigr] \\
% &\leq{} n^L\mathcal A\,\tau\sqrt{nd} + \frac{Ln^L\mathcal A\,\|Z\|_F}{\sigma^2} \sqrt{16R^2\tau^2d+2\tau^4d(d+2)},
% \end{aligned}
% \]
% when extended to the entire GNN.
% }
\] {which, letting $\mathcal A:=\prod_{\ell=0}^{L-1}A_\ell$ with $A_\ell$ defined as before, yields
\[
\begin{aligned}
&\mathbb E\bigl[
\|\Phi_{\mathcal W}(Z',S')-\Phi_{\mathcal W}(Z,S)\|_F
\bigr] \\
&\leq{} n^L\mathcal A\,\tau\sqrt{nD} + \frac{Ln^L\mathcal A\,\|Z\|_F}{\sigma^2} \sqrt{16R^2\tau^2D+2\tau^4D(D+2)},
\end{aligned}
\]
when extended to the entire GNN.
}
\end{corollary}
{\begin{proof}[Proof sketch]
For $i\neq j$, independence gives $e_i-e_j\sim\mathcal N(0,2\tau^2I_D)$, and hence
\[
\mathbb E\|e_i-e_j\|^2=2\tau^2D,
\qquad
\mathbb E\|e_i-e_j\|^4=4\tau^4D(D+2).
\]
Summing over all pairs and using the deterministic Gaussian-kernel perturbation bound gives an upper bound on $\mathbb E\|S'-S\|_F^2$. Jensen's inequality then yields
\[
\mathbb E\|S'-S\|_F
\le
\frac{n}{\sigma^2}
\sqrt{16R^2\tau^2D+2\tau^4D(D+2)}.
\]

For the GNN estimate, apply Theorem~\ref{thm:main}. Using $\|S'-S\|_2\le\|S'-S\|_F$, taking expectations, and using $\mathbb E \|E\|_F \leq \tau \sqrt{nD}$ together with the kernel bound above gives the stated expected GNN deviation. Finally, since $S_{ij},S'_{ij}\in[0,1]$, we have $\rho\le n$, which gives the simplified bound.
\end{proof}}
{
\begin{corollary}[High-probability kernel and GNN deviation]
\label{cor:hpb}
Under the same setup and assumptions, for any
$\delta\in(0,1)$, with probability at least $1-\delta$,
\[
\|S'-S\|_F
\leq \frac{n}{\sigma^2}
\left(c_1\tau R\sqrt{A_n(\delta)}
+c_2\tau^2\sqrt{B_n(\delta)}\right),
\]
where
% {\small
% \begin{align*}
%     A_n(\delta):= d+\sqrt{\frac{d\log(1/\delta)}{n}}+\log\frac{1}{\delta}, \quad B_n(\delta):=
% d^2+d\log\frac{1}{\delta}+\log^2\frac{1}{\delta}.
% \end{align*}}
\[
A_n(\delta):=
D+\sqrt{\frac{D\log(1/\delta)}{n}}+\log\frac{1}{\delta},
\]\[
B_n(\delta):=
D^2+D\log\frac{1}{\delta}+\log^2\frac{1}{\delta}.
\]
\\
\noindent Moreover, let $\Phi_{\ccalW}$ be an $L$-layer GNN with
$L_\ell$-Lipschitz activations satisfying $p_\ell(0)=0$, and define
\[
\mathcal A_{\ccalW}:=\prod_{\ell=0}^{L-1}L_\ell\|W_\ell\|_2,
\qquad
\rho:=\max\{\|S\|_2,\|S'\|_2\}.
\]
Define also
\[
q_\delta:=
\tau\sqrt{
nD+2\sqrt{nD\log(2/\delta)}
+2\log(2/\delta)},
\]\[
\kappa_\delta:=
\frac{n}{\sigma^2}
\left(
c_1\tau R\sqrt{A_n(\delta/2)}
+
c_2\tau^2\sqrt{B_n(\delta/2)}
\right).
\]
Then, with probability at least $1-\delta$,
\[
\bigl\|\Phi_{\ccalW}(Z',S')-\Phi_{\ccalW}(Z,S)\bigr\|_F
\leq
n^L\mathcal A_{\ccalW}q_\delta
+
Ln^{L-1}\mathcal A_{\ccalW}\|Z\|_F\kappa_\delta.
\]
\end{corollary}}
{\begin{proof}[Proof sketch] After summing over all pairs $(i,j)$, Lemma~\ref{lem:entry} gives a deterministic upper bound on $\|S'-S\|_F^2$ in terms of $\sum_{i,j}\|e_i-e_j\|^2$ and $\sum_{i,j}\|e_i-e_j\|^4$. The quadratic term is bounded using $\sum_{i,j}\|e_i-e_j\|^2 \le 2n\|E\|_F^2,$
% \[
% \sum_{i,j}\|e_i-e_j\|^2 \le 2n\|E\|_F^2,
% \]
together with the Laurent--Massart tail bound for $\|E\|_F^2/\tau^2\sim\chi^2_{nD}$ \cite{laurent2000adaptive}. The quartic term is a fourth degree Gaussian polynomial in $e_1,\dots,e_n$ and can be controlled by a Gaussian-error concentration inequality. Combining these two estimates gives the stated high-probability bound on $\|S'-S\|_F$.

For the GNN output, apply Theorem~\ref{thm:main} and use $\|S'-S\|_2\le\|S'-S\|_F$. Laurent--Massart gives $\|E\|_F\le q_\delta$ with probability at least $1-\delta/2$ , while the kernel bound above gives $\|S'-S\|_F\le\kappa_\delta$ with probability at least $1-\delta/2$. A union bound makes both estimates hold simultaneously with probability at least $1-\delta$, yielding the claimed GNN deviation bound. Again, $\rho \leq n$ gives the final simplified estimate.
\end{proof}}
% \color{blue}{\begin{proof}[Proof sketch] After summing over all pairs $(i,j)$, Lemma~\ref{lem:entry} gives a deterministic upper bound on $\|S'-S\|_F^2$ in terms of $\sum_{i,j}\|e_i-e_j\|^2$ and $\sum_{i,j}\|e_i-e_j\|^4$. The quadratic term is bounded using $\sum_{i,j}\|e_i-e_j\|^2 \le 2n\|E\|_F^2,$
% % \[
% % \sum_{i,j}\|e_i-e_j\|^2 \le 2n\|E\|_F^2,
% % \]
% together with the Laurent--Massart tail bound for $\|E\|_F^2/\tau^2\sim\chi^2_{nd}$ \cite{laurent2000adaptive}. The quartic term is a fourth degree Gaussian polynomial in $e_1,\dots,e_n$ and can be controlled by a Gaussian-error concentration inequality. Combining these two estimates gives the stated high-probability bound on $\|S'-S\|_F$.

% For the GNN output, apply Theorem~\ref{thm:main} and use $\|S'-S\|_2\le\|S'-S\|_F$. Laurent--Massart gives $\|E\|_F\le q_\delta$ with probability at least $1-\delta/2$ , while the kernel bound above gives $\|S'-S\|_F\le\kappa_\delta$ with probability at least $1-\delta/2$. A union bound makes both estimates hold simultaneously with probability at least $1-\delta$, yielding the claimed GNN deviation bound. Again, $\rho \leq n$ gives the final simplified estimate.
% \end{proof}}

Both results inherit the $\sigma^{-2}$ and $R$ dependencies of Proposition~\ref{prop:kernel} and make explicit the roles of the perturbation variance $\tau^2$ and the embedding dimension $D$. The expected bound in Corollary~\ref{cor:expect} behaves as $4R\tau\sqrt{D}$ for small $\tau$, so that the expected deviation is linear in the noise level, and as $\tau^2\sqrt{2D(D+2)}$ for large $\tau$, where the quartic correction dominates. In either regime, higher-dimensional embeddings expose the kernel to more independent noise directions, with the effect amplified for large perturbation variance.

These corollaries connect naturally to the probabilistic filter analysis of~\cite{zhang2025stabilitygraphconvolutionalneural}, which studies stability through a \emph{filter}-level perturbation $E_g := H(S') - H(S)$ and keeps $\|E_g\|$ as a black-box input. Using the telescoping identity $S'^{k}-S^{k} = \sum_{j=0}^{k-1} S'^{j}(S'-S)\,S^{k-1-j}$ applied to $H(S) = \sum_{k} h_k S^k$, $\|E_g\|$ is bounded by a data-independent polynomial in $\max(\|S\|,\|S'\|) \cdot\|S'-S\|$. Our results then supply explicit worst-case, expected, and high-probability controls on $\|E_g\|$ in terms of the embedding perturbation $E$, turning the two analyses into complementary pieces operating at the operator and filter levels.

% \blue{The unnormalized Gaussian kernel leads to a spectral norm potentially scaling with the number of nodes ($\|S\|_2 \leq n$). Common alternatives include symmetric degree normalization, $\widehat S=D^{-1/2}SD^{-1/2}$, with $D_{ii}=\sum_j S_{ij}$, for which $\|\widehat S\|_2=1$, as well as row normalization, i.e., $P=D^{-1}S$, yielding a row-stochastic propagation matrix satisfying $\|P\|_\infty=1$. However, these require control of the perturbation effects on the degree matrices. Additionally, these stability bounds using the Frobenius norm measure the aggregate deviation over all kernel entries, representing the most natural quantity for comparing the full perturbed and unperturbed graph. In the GNN stability estimate, the operator perturbation naturally appears with the spectral norm, as $S'-S$ acts linearly on hidden representations. Passing from spectral to Frobenius norm, via $\|S'-S\|_2\le \|S'-S\|_F$,
% % \[
% % \|S'-S\|_2\le \|S'-S\|_F
% % \]
% therefore gives a slightly weaker but more directly interpretable bound.}
{The unnormalized Gaussian kernel leads to a spectral norm potentially scaling with the number of nodes ($\|S\|_2 \leq n$). Common alternatives include symmetric degree normalization, $\widehat S=D^{-1/2}SD^{-1/2}$, with $D_{ii}=\sum_j S_{ij}$, for which $\|\widehat S\|_2=1$, as well as row normalization, i.e., $P=D^{-1}S$, yielding a row-stochastic propagation matrix satisfying $\|P\|_\infty=1$. However, these require control of the perturbation effects on the degree matrices. Additionally, these stability bounds using the Frobenius norm measure the aggregate deviation over all kernel entries, representing the most natural quantity for comparing the full perturbed and unperturbed graph. In the GNN stability estimate, the operator perturbation naturally appears with the spectral norm, as $S'-S$ acts linearly on hidden representations. Passing from spectral to Frobenius norm, via $\|S'-S\|_2\le \|S'-S\|_F$,
% \[
% \|S'-S\|_2\le \|S'-S\|_F
% \]
therefore gives a slightly weaker but more directly interpretable bound.}

% \noindent\red{C: I liked the spectral norm control via kernel normalization, and how and when that could be applied to get a tighter bound. Nonetheless, it is lengthy. If you can write it in one paragraph, we can keep it; otherwise, let's add this as a discussion in the appendix. Moreover, both those (blue) paragraphs and the paragraph relating our results with \cite{zhang2025stabilitygraphconvolutionalneural} (preceding one) can be put as Remarks – provided that we can shorten the former.}
\section{Experimental Results}
\label{sec:experiments}

We validate the bounds of Section~\ref{sec:method} on four image-classification benchmarks: CIFAR10~\cite{krizhevsky2009learning}, FMNIST~\cite{xiao2017fashion}, PathMNIST~\cite{medmnistv1}, and FER2013~\cite{goodfellow2013challenges}. Embeddings are produced by an 8-block CNN-VAE encoder and fed to a two-layer weighted SAGEConv GNN with a ReLU in between. We consider three architectures: the CNN encoder trained as a plain classifier (C); the same CNN composed with the GNN and trained end-to-end (CG); and the CG pipeline with the encoder frozen after end-to-end training (F-CG). Graphs are built as in Section~\ref{sec:method}, with $k=1000$ nearest neighbors and dataset-specific bandwidths $\sigma \in \{0.8, 1, 4, 5\}$ for FMNIST, PathMNIST, FER2013, and CIFAR10, respectively.

\textbf{Stability protocol.} At inference time, we perturb the embeddings of the CG pipeline as follows. We partition the nodes into batches and, for each batch, draw $\xi \sim \mathcal{N}(0, I_D)$, normalize $\hat{\xi} = \xi/\|\xi\|_2$, and set $e_i = \varepsilon\, z_{\mathrm{std}} \odot \hat{\xi}$ for every node $i$ in the batch, where $z_{\mathrm{std}}$ is the coordinate-wise standard deviation of $Z$ and $\varepsilon > 0$ is the perturbation magnitude. Nodes in different batches receive different shifts, so the kernel changes. We consider seven magnitudes $\varepsilon \in \{1\times 10^{-4}, 5\times 10^{-4}, 1\times 10^{-3}, 5\times 10^{-3}, 1\times 10^{-2}, 5\times 10^{-2}, 1\times 10^{-1}\}$ covering four orders of magnitude, plus the unperturbed baseline $\varepsilon=0$. For each $\varepsilon$, we report the perturbed test accuracy and the mean logit deviation $\Delta f := \tfrac{1}{n}\|\Phi_\ccalW(Z', S') - \Phi_\ccalW(Z, S)\|_2$, which is the output-level quantity bounded in Theorem~\ref{thm:main}. We also monitored the flip rate and the empirical Lipschitz ratio $\|\Phi_\ccalW(Z', S') - \Phi_\ccalW(Z, S)\|_2 / \|E\|_F$. The former was identically zero across all settings, and the latter essentially constant, so both are omitted from the table for brevity.

\begin{table}[t]
\centering
\caption{Perturbed test accuracy (Acc) and mean logit deviation ($\Delta f$) for the CG model across four benchmarks.}
\label{tab:stability_combined}
\renewcommand{\arraystretch}{1.1}
\setlength{\tabcolsep}{3pt}
\footnotesize
\begin{tabular}{@{}c|cc|cc|cc|cc@{}}
\toprule
& \multicolumn{2}{c|}{\textbf{CIFAR10}} & \multicolumn{2}{c|}{\textbf{FMNIST}} & \multicolumn{2}{c|}{\textbf{PathMNIST}} & \multicolumn{2}{c}{\textbf{FER2013}} \\
$\varepsilon$ & Acc & $\Delta f$ & Acc & $\Delta f$ & Acc & $\Delta f$ & Acc & $\Delta f$ \\
\midrule
0     & 0.8075 & ---    & 0.9220 & ---    & 0.9978 & ---    & 0.9489 & ---    \\
1e-4  & 0.8075 & 0.0000 & 0.9220 & 0.0000 & 0.9978 & 0.0000 & 0.9489 & 0.0000 \\
5e-4  & 0.8075 & 0.0004 & 0.9220 & 0.0002 & 0.9978 & 0.0002 & 0.9489 & 0.0001 \\
1e-3  & 0.8075 & 0.0005 & 0.9220 & 0.0004 & 0.9978 & 0.0003 & 0.9489 & 0.0002 \\
5e-3  & 0.8075 & 0.0006 & 0.9220 & 0.0022 & 0.9978 & 0.0017 & 0.9489 & 0.0010 \\
1e-2  & 0.8074 & 0.0009 & 0.9220 & 0.0044 & 0.9978 & 0.0035 & 0.9489 & 0.0020 \\
5e-2  & 0.8075 & 0.0031 & 0.9220 & 0.0220 & 0.9978 & 0.0173 & 0.9488 & 0.0098 \\
1e-1  & 0.8074 & 0.0061 & 0.9220 & 0.0439 & 0.9978 & 0.0346 & 0.9489 & 0.0196 \\
\bottomrule
\end{tabular}
\end{table}

\begin{figure}[t]
    \centering
    \includegraphics[width=.8\linewidth,height=4cm]{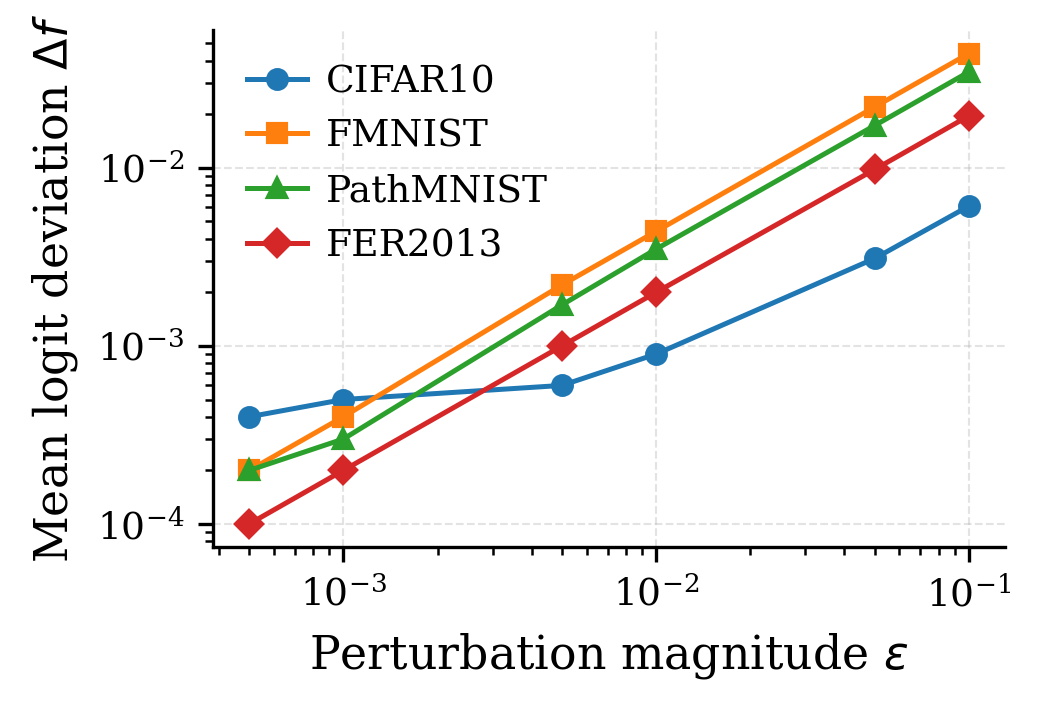}
    \caption{Mean logit deviation $\Delta f$ versus perturbation magnitude $\varepsilon$ (log-log), for the CG model. The near-linear trend over four decades of $\varepsilon$ matches the small-perturbation regime of Theorem~\ref{thm:main}.}
    \label{fig:stability}
\end{figure}

Table~\ref{tab:stability_combined} reports the results. Test accuracy is unaffected by perturbations up to $\varepsilon = 10^{-1}$, and the mean logit deviation $\Delta f$ grows approximately linearly with $\varepsilon$ on all datasets, which matches the small-perturbation regime of Theorem~\ref{thm:main}, where the quartic correction in $\|E\|_F$ is not yet active. Figure~\ref{fig:stability} confirms this trend on log-log scales, where the near-linear slopes are apparent over the full range of $\varepsilon$. The relative ordering of datasets by slope is also consistent with the $\sigma^{-2}$ dependence of the kernel bound: FMNIST, the smallest-$\sigma$ setting, has the steepest slope, while CIFAR10, the largest-$\sigma$ setting, has the shallowest.

\textbf{Manifold vs.\ embedding-space sampling.} Table~\ref{tab:test_acc_combined} contrasts test accuracy under uniform manifold sampling (M), which the theory requires, and uniform embedding-space sampling (S). Across datasets and models, the gap stays below one percentage point, so enforcing the assumption is essentially cost-free. Removing the identically-distributed requirement of Corollaries~\ref{cor:expect}--\ref{cor:hpb} – by dropping the coordinate-wise rescaling $z_{\mathrm{std}}$ – leaves $\Delta f$ unchanged up to reported precision, agreeing with \Cref{thm:main} determinism.
% in agreement with the deterministic nature of Theorem~\ref{thm:main}.

\begin{table}[t]
\centering
\caption{Test accuracy under uniform manifold (M) vs.\ embedding-space (S) sampling. C: CNN; CG: CNN+GNN; F-CG: frozen-encoder CNN+GNN.}
\label{tab:test_acc_combined}
\renewcommand{\arraystretch}{1.1}
\setlength{\tabcolsep}{3pt}
\footnotesize
\begin{tabular}{@{}c|cc|cc|cc|cc@{}}
\toprule
& \multicolumn{2}{c|}{\textbf{CIFAR10}} & \multicolumn{2}{c|}{\textbf{FMNIST}} & \multicolumn{2}{c|}{\textbf{PathMNIST}} & \multicolumn{2}{c}{\textbf{FER2013}} \\
Model & M & S & M & S & M & S & M & S \\
\midrule
C     & 0.8042 & 0.8075 & 0.9137 & 0.9155 & 0.7372 & 0.6867 & 0.9964 & 0.9969 \\
CG    & 0.8088 & 0.8141 & 0.9246 & 0.9240 & 0.9978 & 0.9990 & 0.9489 & 0.9527 \\
F-CG  & 0.8052 & 0.8173 & 0.9134 & 0.9162 & 0.7026 & 0.7065 & 0.9978 & 0.9978 \\
\bottomrule
\end{tabular}
\end{table}
\section{Conclusions}
\label{sec:conclusions}

We developed an end-to-end stability analysis of geometric GNNs on graphs built from embeddings of manifold-valued data. Starting from a perturbation model at the level of the embeddings, we derived deterministic, expected, and high-probability bounds on the induced Gaussian-kernel deviation and propagated them through the GNN to obtain an output-stability guarantee that makes explicit the roles of the kernel bandwidth, embedding geometry, perturbation energy, sample size, and network amplification, and that composes naturally with probabilistic filter-level analyses. 
Experiments on four image-classification benchmarks confirm the qualitative picture predicted by the theory: logit deviations grow proportionally to the perturbation magnitude, with a dataset ordering that tracks the polynomial dependence on $\sigma$ of the kernel bound. Tighter control of the network amplification and the interaction with Laplace--Beltrami convergence are natural next steps.

\bibliographystyle{ieeetr}
\bibliography{refs,myIEEEabrv,bib-cumulative}

\clearpage % appendix starts on its own page, after the 6 pages of main text + references
\section{Appendix}
\label{sec:appendix}

\begin{proof}[Proof of Lemma III.3] We have $r_{i,j} = |z_i-z_j|^2$. Expanding the perturbed distances yields \[ r'_{ij}=|z'_i-z'_j|^2 = |(z_i+e_i)-(z_j+e_j)|^2 =|(z_i-z_j)+(e_i-e_j)|^2 \] \[ = |z_i-z_j|^2+2(z_i-z_j)^\top(e_i-e_j)+|e_i-e_j|^2 \] 
so \[ r'_{ij}-r_{ij}=2(z_i-z_j)^\top(e_i-e_j) + |e_i-e_j|^2. \]
By Cauchy-Schwarz, the triangle inequality, and $|z_i| \leq R$,
\[|(z_i-z_j)^T(e_i-e_j)| \leq |z_i-z_j| |e_i - e_j | \leq (|z_i|+|z_j|)|e_i - e_j| \] \[\leq 2R |e_i - e_j |. \] Hence \[ |r'_{ij}-r_{ij}| \leq 4R|e_i-e_j| + |e_i-e_j|^2. \] 
Let $k:[0, \infty) \mapsto (0,1]$ be the Gaussian kernel defined by $k(r)=\exp(-\tfrac{r}{2\sigma^2})$, for $r \geq 0$. Then $k$ is continuously differentiable on $[0, \infty)$ and \[ k'(r) = -\frac{1}{2\sigma^2}\exp\left(-\frac{r}{2\sigma^2}\right). \] By the Mean Value Theorem \[ |k(r')-k(r)| = |k'(\xi)| \cdot |r' - r| \] for some $\xi$ between $r$ and $r'$, and as $|k'(r)|\le 1/(2\sigma^2)$, we have \[|k(r')-k(r)| \leq 1/2\sigma^2 \cdot |r'-r|.\]
Noting that $k(r)$ is a Gaussian kernel entry, using $S'_{ij}$ and $S_{ij}$ in place of $k(r')$ and $k(r)$ respectively yields
\[ |S'_{ij} - S_{ij}| \leq \frac{1}{2\sigma^2}|r'_{ij}-r_{ij}| \leq \frac{1}{2\sigma^2}(4R|e_i-e_j| + |e_i - e_j|^2). \] Then, using $(a+b)^2 \leq 2a^2+2b^2$, \[ |S'_{ij} - S_{ij}|^2 \leq \frac{1}{2\sigma^4}(16R^2|e_i-e_j|^2+|e_i-e_j|^4). \]
\end{proof}
\begin{proof}[Proof of Proposition III.4]
We can take our result from Lemma III.3 and sum over each node pairing $(i,j)$ to get \[||S'-S||^2_F \leq \frac{1}{2\sigma^4}\sum_{(i,j)}(16R^2|e_i-e_j|^2+|e_i-e_j|^4).\] We then can bound the two terms in the sum on the right-hand side. For the quadratic term, by direct expansion, \[ \sum_{i,j}|e_i-e_j|^2
= \sum_{i,j}\big(|e_i|^2+|e_j|^2-2e_i^\top e_j\big) \] \[
= \sum_{i,j}|e_i|^2 + \sum_{i,j}|e_j|^2 - \sum_{i,j}2e_i^\top e_j \] \[ = \sum_i\sum_j|e_i|^2 + \sum_i\sum_j|e_j|^2 - 2\sum_i\sum_j e_i^\top e_j \] \[ = 2n\sum_i|e_i|^2 - 2\Big(\sum_ie_i^\top\Big)\Big(\sum_j e_j \Big) \]
\[ = 2n\sum_{i}|e_i|^2 - 2\Big|\sum_i e_i\Big|^2
\leq 2n\sum_i|e_i|^2 = 2n|E|_F^2.\]
Thus
\[\sum_{i,j}16R^2|e_i-e_j|^2 \leq 16R^2\cdot 2n\|E\|_F^2 = 32nR^2\|E\|_F^2.\]
For the quartic term,
\[
    \sum_{i,j=1}^n |e_i - e_j|^4 \underset{\triangle-\text{ineq.}}{\leq} \sum_{i,j=1}^n (|e_i| + |e_j|)^4 \nonumber
\]
By H\"older's inequality, we have that:
\begin{align}    
    \sum_{i=1}^n |e_i|^3 &\leq \left(\sum_{i=1}^n |e_i|^4\right)^{3/4}\Big(\sum_{i=1}^n 1\Big)^{1/4} = n^{1/4}\left(\sum_{i=1}^n |e_i|^4\right)^{3/4}, \nonumber \\
    \sum_{i=1}^n |e_i| &\leq \left(\sum_{i=1}^n |e_i|^4\right)^{1/4}\Big(\sum_{i=1}^n 1\Big)^{3/4} = n^{3/4}\left(\sum_{i=1}^n |e_i|^4\right)^{1/4}. \nonumber
\end{align}
Then:
\begin{align}
    \sum_{i,j=1}^n (|e_i - e_j|)^4
    &\leq 10n\sum_{i=1}^n |e_i|^4 + 6\|E\|_F^4. \nonumber
\end{align}
Making the assumption that norms of perturbations are bounded, $\|e_i\|_2^2 \leq \frac{C_1}{n}, \forall i \in [n]$, lets us rewrite this as \[\sum_{i,j=1}^n|e_i-e_j|^4 \leq 10n\sum_{i=1}^n\Big(\frac{C_1}{n}\Big)^2 + 6\|E\|^4_F = 10C_1^2+6\|E\|_F^4\]
Using these bounds in the original inequality yields
\[ \|S'-S\|_F^2 \le \frac{1}{2\sigma^4}\big(32nR^2\|E\|_F^2 + 10C_1^2+6\|E\|_F^4\big) \]
Taking square roots,
\[ \|S'-S\|_F \leq \frac{\sqrt{n}}{\sigma^2}\sqrt{16R^2\|E\|_F^2 + 5\frac{C_1^2}{n}+ 3\frac{\|E\|_F^4}{n}}. \]
\end{proof}

\begin{proof}[Proof of Theorem~\ref{thm:main}]Let
\[
\delta_\ell
:=
\|\widetilde H^{(\ell)}-H^{(\ell)}\|_F,
\qquad
\Delta S :=\|S'-S\|_2.
\]
Since $\widetilde H^{(0)}=Z+E$ and $H^{(0)}=Z$, we have
\[
\delta_0=\|E\|_F.
\]

First, we control the size of the unperturbed hidden representations.
Because $p_\ell(0)=0$ and $p_\ell$ is $L_\ell$-Lipschitz,
\[
\|p_\ell(X)\|_F
=
\|p_\ell(X)-p_\ell(0)\|_F
\le
L_\ell\|X\|_F.
\]
Therefore,
\[
\begin{aligned}
\|H^{(\ell+1)}\|_F
&=
\|p_\ell(SH^{(\ell)}W_\ell)\|_F \\
&\le
L_\ell\|SH^{(\ell)}W_\ell\|_F \\
&\le
L_\ell\|S\|_2\|H^{(\ell)}\|_F\|W_\ell\|_2 \\
&=
A_\ell\|S\|_2\|H^{(\ell)}\|_F.
\end{aligned}
\]
Since $\|S\|_2\le \rho$, iterating this inequality gives
\[
\|H^{(\ell)}\|_F
\le
\left(\prod_{k=0}^{\ell-1}A_k\right)
\rho^\ell
\|Z\|_F,
\]
with the convention that an empty product is equal to $1$.

Next, we derive a recursion for the representation error. By the
Lipschitz continuity of $p_\ell$,
\[
\begin{aligned}
\delta_{\ell+1}
&=
\|p_\ell(S'\widetilde H^{(\ell)}W_\ell)
-
p_\ell(SH^{(\ell)}W_\ell)\|_F \\
&\le
L_\ell
\|S'\widetilde H^{(\ell)}W_\ell
-
SH^{(\ell)}W_\ell\|_F \\
&\le
L_\ell\|W_\ell\|_2
\|S'\widetilde H^{(\ell)}
-
SH^{(\ell)}\|_F \\
&=
A_\ell
\|S'\widetilde H^{(\ell)}
-
SH^{(\ell)}\|_F.
\end{aligned}
\]
Using the decomposition
\[
S'\widetilde H^{(\ell)}
-
SH^{(\ell)}
=
S'(\widetilde H^{(\ell)}-H^{(\ell)})
+
(S'-S)H^{(\ell)},
\]
we obtain
\[
\begin{aligned}
\delta_{\ell+1}
&\le
A_\ell
\left(
\|S'\|_2
\|\widetilde H^{(\ell)}-H^{(\ell)}\|_F
+
\|S'-S\|_2\|H^{(\ell)}\|_F
\right) \\
&=
A_\ell
\left(
\|S'\|_2\delta_\ell
+
\Delta S\|H^{(\ell)}\|_F
\right) \\
&\le
A_\ell
\left(
\rho\delta_\ell
+
\Delta S\|H^{(\ell)}\|_F
\right).
\end{aligned}
\]
Substituting the previous bound on $\|H^{(\ell)}\|_F$, we get
\[
\delta_{\ell+1}
\le
A_\ell
\left(
\rho\delta_\ell
+
\Delta S
\left(\prod_{k=0}^{\ell-1}A_k\right)
\rho^\ell
\|Z\|_F
\right).
\]

We now prove by induction that, for every $\ell=0,\dots,L$,
\[
\delta_\ell
\le
\left(\prod_{k=0}^{\ell-1}A_k\right)
\left(
\rho^\ell\|E\|_F
+
\ell\rho^{\ell-1}\Delta S\|Z\|_F
\right),
\]
where the second term is interpreted as $0$ when $\ell=0$.

For $\ell=0$, the right-hand side is $\|E\|_F$, so the claim follows
from $\delta_0=\|E\|_F$. Assume now that the claim holds for some
$\ell\in\{0,\dots,L-1\}$. Then
\[
\begin{aligned}
\delta_{\ell+1}
&\le
A_\ell
\Bigg[
\rho
\left(\prod_{k=0}^{\ell-1}A_k\right)
\left(
\rho^\ell\|E\|_F
+
\ell\rho^{\ell-1}\Delta S \|Z\|_F
\right) \\
&+
\Delta S
\left(\prod_{k=0}^{\ell-1}A_k\right)
\rho^\ell
\|Z\|_F \Bigg] \\
&=
\left(\prod_{k=0}^{\ell}A_k\right)
\left(
\rho^{\ell+1}\|E\|_F
+
\ell\rho^\ell \Delta S\|Z\|_F
+
\rho^\ell \Delta S\|Z\|_F
\right) \\
&=
\left(\prod_{k=0}^{\ell}A_k\right)
\left(
\rho^{\ell+1}\|E\|_F
+
(\ell+1)\rho^\ell \Delta S\|Z\|_F
\right).
\end{aligned}
\]
Thus the induction is complete. \\
Taking $\ell=L$, we obtain
\[
\delta_L
\le
\mathcal A_{\mathcal W}
\left(
\rho^L\|E\|_F
+
L\rho^{L-1}\Delta S\|Z\|_F
\right)
\]
which is the desired result.
\end{proof}

\begin{proof}[Proof of Corollary III.6]
For $i\neq j$, independence of the perturbations implies
\[
e_i-e_j\sim\mathcal N(0,2\tau^2I_D).
\]
Hence,
\[
\mathbb E\Big[\|e_i-e_j\|^2\Big]=2\tau^2D,
\qquad
\mathbb E\Big[\|e_i-e_j\|^4\Big]
=4\tau^4D(D+2).
\]
For $i=j$, we have $e_i-e_j=0$. Therefore,
\[
\mathbb E\Big[\sum_{i,j}\|e_i-e_j\|^2\Big]
=
2n(n-1)\tau^2D
\leq 2n^2\tau^2D,
\]
and
\[
\mathbb E\Big[\sum_{i,j}\|e_i-e_j\|^4\Big]
=
4n(n-1)\tau^4D(D+2)
\leq
4n^2\tau^4D(D+2).
\]

\noindent By the deterministic Gaussian-kernel perturbation bound,
\[
\|S'-S\|_F^2
\leq
\frac{1}{2\sigma^4}
\sum_{i,j}
\left(
16R^2\|e_i-e_j\|^2
+
\|e_i-e_j\|^4
\right).
\]
Taking expectations gives
\[
\begin{aligned}
\mathbb E\|S'-S\|_F^2
&\leq
\frac{1}{2\sigma^4}
\left(
16R^2\cdot 2n^2\tau^2D
+
4n^2\tau^4D(D+2)
\right) \\
&=
\frac{n^2}{\sigma^4}
\left(
16R^2\tau^2D
+
2\tau^4D(D+2)
\right).
\end{aligned}
\]
Since $x\mapsto \sqrt{x}$ is concave, Jensen's inequality yields
\[
\begin{aligned}
\mathbb E\Big[\|S'-S\|_F\Big]
&\leq
\sqrt{\mathbb E\Big[\|S'-S\|_F^2\Big]} \\
&\leq
\frac{n}{\sigma^2}
\sqrt{16R^2\tau^2D+2\tau^4D(D+2)}.
\end{aligned}
\]
For the GNN claim, we apply Theorem~\ref{thm:main}. It gives
\[
\|\Phi_{\mathcal W}(Z',S')-\Phi_{\mathcal W}(Z,S)\|_F \]\[
\leq
\mathcal A_{\mathcal W}\rho^L\|E\|_F
+
L\mathcal A_{\mathcal W}\rho^{L-1}\|Z\|_F\|S'-S\|_2.
\]
Using $\|S'-S\|_2\leq\|S'-S\|_F$ and taking expectations,
\[
\mathbb E\bigl[
\|\Phi_{\mathcal W}(Z',S')-\Phi_{\mathcal W}(Z,S)\|_F
\bigr] \] \[
\leq{}
\mathcal A_{\mathcal W}\rho^L\,\mathbb E\|E\|_F
+
L\mathcal A_{\mathcal W}\rho^{L-1}\|Z\|_F\,
\mathbb E\|S'-S\|_F.
\]
Finally,
\[
\mathbb E\Big[\|E\|_F\Big]
\leq
\sqrt{\mathbb E\|E\|_F^2}
=
\sqrt{n\tau^2D}
=
\tau\sqrt{nD}.
\]
Substituting this inequality and the expected kernel bound,
\[
\mathbb E\bigl[
\|\Phi_{\mathcal W}(Z',S')-\Phi_{\mathcal W}(Z,S)\|_F
\bigr]
\leq
\mathcal A_{\mathcal W}\rho^L\tau\sqrt{nD}
\quad + \] \[
\frac{L\mathcal A_{\mathcal W}\rho^{L-1}\|Z\|_F n}{\sigma^2}
\sqrt{16R^2\tau^2D+2\tau^4D(D+2)}.
\]
This proves the first GNN bound. Since the entries of $S$ and $S'$ lie in
$[0,1]$, we have
\[
\|S\|_2,\|S'\|_2\leq n,
\]
and therefore $\rho\le n$. Substituting this into the preceding estimate
yields
\[
\mathbb E\bigl[
\|\Phi_{\mathcal W}(Z',S')-\Phi_{\mathcal W}(Z,S)\|_F
\bigr] \leq
n^L\mathcal A_{\mathcal W}\tau\sqrt{nD}
\quad + \] \[
\frac{Ln^L\mathcal A_{\mathcal W}\|Z\|_F}{\sigma^2}
\sqrt{16R^2\tau^2D+2\tau^4D(D+2)}.
\]
\end{proof}
\begin{proof}[Proof of Corollary III.7]
We first prove the stated high-probability kernel perturbation bound. From
Lemma~1, for every pair $(i,j)$,
\[
|S'_{ij}-S_{ij}|^2
\leq
\frac{1}{2\sigma^4}
\left(
16R^2|e_i-e_j|^2+|e_i-e_j|^4
\right).
\]
Summing over all pairs gives the deterministic estimate
\[
\|S'-S\|_F^2
\leq
\frac{1}{2\sigma^4}
\sum_{i,j}
\left(
16R^2|e_i-e_j|^2+|e_i-e_j|^4
\right).
\]

We now control the quadratic and quartic pairwise perturbation terms. For the
quadratic term, we use the identity
\[
\sum_{i,j}|e_i-e_j|^2
=
2n\sum_{i=1}^n|e_i|^2
-
2\left|\sum_{i=1}^n e_i\right|^2
\le
2n\|E\|_F^2.
\]
Since $e_i\sim\mathcal N(0,\tau^2 I_D)$ independently,
\[
\frac{\|E\|_F^2}{\tau^2}\sim\chi^2_{nD}.
\]
We use the Laurent--Massart chi-square upper-tail inequality \cite{laurent2000adaptive}. If $X\sim\chi_m^2$, then for every $t>0$,
\[
\mathbb P\left(
X\ge m+2\sqrt{mt}+2t
\right)
\le e^{-t}.
\]
Applying this with $X=\|E\|_F^2/\tau^2$, $m=nD$, and
$t=\log(1/\delta)$ gives, with probability at least $1-\delta$,
\[
\|E\|_F^2
\le
\tau^2
\left(
nD+2\sqrt{nD\log(1/\delta)}
+2\log\frac{1}{\delta}
\right).
\]
Therefore,
\[
\sum_{i,j}|e_i-e_j|^2
\le
2n\tau^2
\left(
nD+2\sqrt{nD\log(1/\delta)}
+2\log\frac{1}{\delta}
\right).
\]
Equivalently, after absorbing numerical constants into a universal constant
$C>0$,
\[
\sum_{i,j}|e_i-e_j|^2
\le
C n^2\tau^2
\left(
D+\sqrt{\frac{D\log(1/\delta)}{n}}
+\frac{\log(1/\delta)}{n}
\right).
\]
Since $n\ge 1$, this implies
\[
\sum_{i,j}|e_i-e_j|^2
\le
C n^2\tau^2 A_n(\delta),
\]
where
\[
A_n(\delta)
=
D+\sqrt{\frac{D\log(1/\delta)}{n}}
+\log\frac{1}{\delta}.
\]
For the quartic term, observe that
\[
\sum_{i,j}|e_i-e_j|^4
\]
is a degree-four polynomial in the Gaussian variables
$e_1,\dots,e_n$. We use a concentration inequality for Gaussian
polynomials \cite{latala2006estimates}.
Applied to this degree-four Gaussian polynomial, it implies that there is a
universal constant $C>0$ such that, for every $\delta\in(0,1)$, with
probability at least $1-\delta$,
\[
\sum_{i,j}|e_i-e_j|^4
\le
C n^2\tau^4
\left(
D^2+D\log\frac{1}{\delta}
+\log^2\frac{1}{\delta}
\right).
\]
Equivalently,
\[
\sum_{i,j}|e_i-e_j|^4
\le
C n^2\tau^4 B_n(\delta),
\]
where
\[
B_n(\delta)
=
D^2+D\log\frac{1}{\delta}
+\log^2\frac{1}{\delta}.
\]
Indeed, for each pair $(i,j)$,
$e_i-e_j\sim\mathcal N(0,2\tau^2I_D)$, so
\[
\mathbb E|e_i-e_j|^4
=
4\tau^4D(D+2),
\]
and the above concentration inequality controls the deviation of the
degree-four Gaussian polynomial around its mean.
Here $C>0$ denotes a universal constant, which may change from line to line.
Combining the previous three displays and adjusting constants, we obtain w.p. at least $1-\delta$,
\[
\|S'-S\|_F^2
\leq
\frac{n^2}{\sigma^4}
\left(
c_1^2\tau^2R^2A_n(\delta)
+
c_2^2\tau^4B_n(\delta)
\right).
\]
Taking square roots and using $\sqrt{a+b}\leq \sqrt a+\sqrt b$ yields
\[
\|S'-S\|_F
\leq
\frac{n}{\sigma^2}
\left(
c_1\tau R\sqrt{A_n(\delta)}
+
c_2\tau^2\sqrt{B_n(\delta)}
\right),
\]
possibly after increasing the universal constants $c_1,c_2>0$. This proves
the first displayed kernel bound. \\

For the GNN bound, Laurent--Massart with $t=\log(2/\delta)$ gives $\|E\|_F\le q_\delta$ with probability at least $1-\delta/2$, and the kernel bound above with failure probability $\delta/2$ gives $\|S'-S\|_F\le\kappa_\delta$. A union bound makes both hold with probability at least $1-\delta$. Substituting into Theorem~III.5 with $\|S'-S\|_2\le\|S'-S\|_F$ and $\rho\le n$ concludes the proof.
\end{proof}

\end{document}